\documentclass[11pt,letterpaper]{article}
\usepackage[letterpaper,margin=1in]{geometry}
\usepackage[T1]{fontenc}
\usepackage{newtxtext}
\usepackage[hyphens]{url}
\usepackage{graphicx}
\usepackage{natbib}
\usepackage{caption}
\usepackage{amsmath,amssymb}
\usepackage{bm}
\usepackage{enumitem}
\usepackage{multirow}
\usepackage{booktabs}
\usepackage{xcolor}

\title{FastDIRE: Accelerating Diffusion-Generated Image Detection with Multi-Level Reconstruction Errors}
\author{Jingye Li, Hongyi Zhou, Yangjun Lu, Jinglai Li, Jin Zhu \\
University of Birmingham \\ 
Shanghai University of Finance and Economics}

\date{}

\begin{document}

\maketitle

\begin{abstract}
Diffusion models can generate highly realistic images, creating a need for accurate and efficient detectors to mitigate potential misuse and associated ethical concerns. Diffusion Reconstruction Error (DIRE) achieves strong detection performance by exploiting the difference between an input image and its diffusion-based reconstruction. However, its default inference procedure requires tens of forward and reverse diffusion steps, each involving an evaluation of a large neural network, which limits practical deployment. 

We propose FastDIRE, a multi-level reconstruction error framework that uses error signals at intermediate noise levels rather than relying solely on the final reconstruction. By aggregating these complementary signals, FastDIRE shortens the diffusion trajectory while retaining discriminative information by properly balancing the estimation bias and variance. Our experiments show that using reconstruction errors from three levels achieves detection accuracy nearly identical to that of DIRE while reducing the number of U-Net evaluations from 40 to 3. Across additional cross-generator, cross-dataset, and image-perturbation experiments, FastDIRE matches or even slightly improves upon DIRE and outperforms a range of baselines.
\end{abstract}

\section{Introduction}\label{sec:intro}
The rapid development of large-scale image generative models has demonstrated an unprecedented capacity to generate high-quality images that closely resemble human-produced ones. Diffusion models~\citep{sohl2015deep,ho2020denoising,song2021ddim} are the most powerful paradigm for training state-of-the-art image generators such as Stable Diffusion~\citep{rombach2022ldm}, DALL-E2~\citep{ramesh2022DALLE2}, Imagen~\citep{saharia2022imagen}, and GLIDE~\citep{nichol2022glide}. However, the strong similarity between model-generated and human-produced images also raises ethical concerns. For example, the potential dissemination of toxic content and misinformation through these images poses a threat to society and could mislead the public. It is therefore urgent to develop methods for detecting images generated by these generative models.

To address this need, various methods~\citep{wang2020cnnspot,frank2020frequency,marra2019fingerprints,tan2024npr,ojha2023unifd} have been proposed. Among them, \citet{wang2023dire} propose an algorithm based on diffusion reconstruction error (DIRE), which achieves strong and robust performance and has become a widely used benchmark. The key idea is to reconstruct an input image with a diffusion model and use the discrepancy between the input and its reconstruction as a feature for determining whether the image is real or generated. This approach has demonstrated strong performance and has been widely adopted as a benchmark~\citep{luo2024lare2,chen2024drct,yan2024aide}. \citet{qi2026did} further provide a geometric explanation for the effectiveness of DIRE.

\begin{figure}[!t]
\centering
\includegraphics[width=1.0\linewidth]{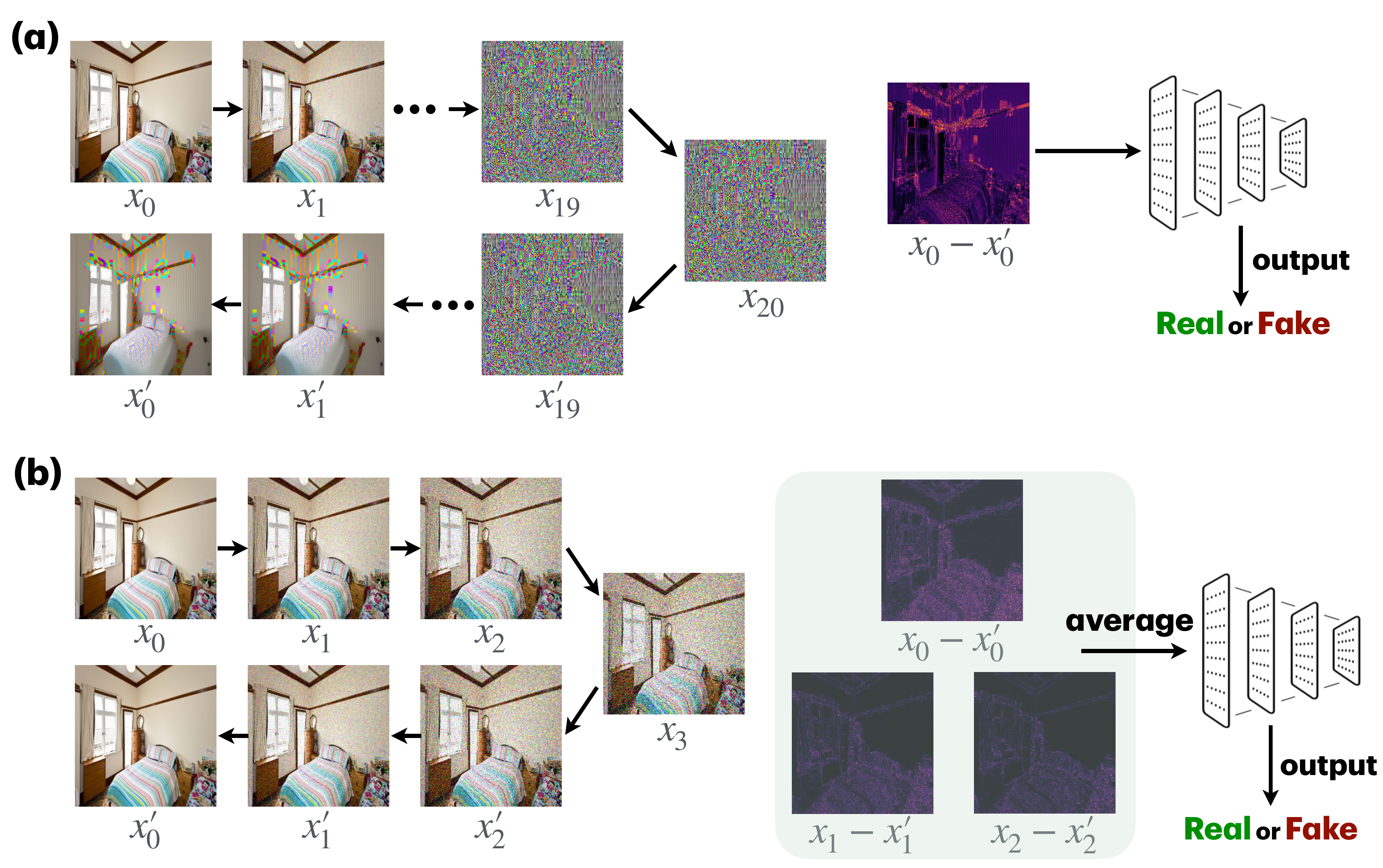}
\vspace*{-12pt}
\caption{Comparison between an existing reconstruction-error-based method and the proposed method. (a) DIRE~\citep{wang2023dire} performs multiple forward and reverse steps to reconstruct the input image and constructs a single reconstruction error. Performing tens of forward and reverse steps constitutes the main computational bottleneck of DIRE. (b) Our method leverages all intermediate noisy and denoised images from a small number of early forward and reverse steps to construct multi-level reconstruction errors. It achieves a speedup by using fewer diffusion steps while maintaining the detection performance of DIRE.}
\label{fig:comparison}
\end{figure}

However, computing DIRE features involves a complete image-reconstruction procedure, as illustrated in Figure~\ref{fig:comparison}(a). This procedure feeds the image through a large neural network (typically a U-Net) to obtain an image output at each step and is repeated tens of times. \citet{luo2024lare2} report that computing the reconstruction error takes approximately two seconds per image. This latency hinders deployment in settings such as real-time content moderation and on-device detection on resource-constrained mobile devices, where computational efficiency is essential~\citep{cavia2024realtime, lanzino2024faster}. Moreover, recent diffusion models can synthesize images at multiple ultra-high resolutions~\citep{he2024scalecrafter, ren2024ultrapixel}. Because DIRE processes the entire image, its runtime grows with the number of pixels in the image, further limiting deployment at high resolutions.

Motivated by the effectiveness of reconstruction errors in detecting fake images, we introduce the concept of multi-level reconstruction error, which uses all images generated during the reconstruction procedure to construct features for fake-image detection (see Figure~\ref{fig:comparison}(b) for an illustration). This differs from DIRE, which uses only the final reconstructed image. We provide an analytical example demonstrating that multi-level reconstruction errors can yield a more accurate estimate than a single reconstruction error by balancing estimation bias and variance. A favorable trade-off can be achieved by selecting a moderate number of forward and reverse passes. Interestingly, this choice simultaneously serves the primary objective of accelerating DIRE. Empirically, we find that using two or three intermediate images achieves the same detection performance as DIRE while reducing the measured wall-clock detection time by a factor of 13. We also compare our method with other efficient methods, such as LaRE$^2$~\citep{luo2024lare2}, and find that it achieves superior and more robust performance.

\section{Related Work}
\label{sec:related}

\subsection{Diffusion Models for Image Generation}
Diffusion models synthesize images by learning to reverse a gradual noising process, from the probabilistic formulation of \citet{sohl2015deep} to denoising diffusion probabilistic models (DDPMs)~\citep{ho2020denoising}. In parallel, score-based generative modeling estimates the gradient of a sequence of noise-perturbed data distributions~\citep{song2019generative}; the reverse-time stochastic differential equation formulation subsequently unified score-based and diffusion models within a continuous-time framework~\citep{song2021score}. Variational diffusion models further clarified the likelihood objective and enabled learned noise schedules~\citep{kingma2021variational}, while latent score-based models moved this process into a compact representation space for more efficient learning and sampling~\citep{vahdat2021score}. Later work improved fidelity, controllability, and generation speed through learned reverse-process variances~\citep{nichol2021improved}, classifier and classifier-free guidance~\citep{dhariwal2021diffusion,ho2022classifierfree}, non-Markovian deterministic sampling~\citep{song2021ddim}, progressive distillation~\citep{salimans2022progressive}, specialized diffusion ODE solvers and one-step velocity fields~\citep{lu2022dpmsolver,geng2025meanflow}, and refinements to training objectives and regularization~\citep{karras2022elucidating,sun2025noiseconditioning,wang2025diffuse}. For high-resolution synthesis, latent diffusion reduces computation by denoising compressed representations~\citep{rombach2022ldm}; Diffusion Transformers replace the conventional U-Net with a scalable transformer backbone~\citep{peebles2023scalable}; rectified-flow transformers extend this scaling paradigm to high-resolution text-to-image generation~\citep{esser2024scaling}; and large-patch pixel-space Transformers revisit direct clean-image prediction without tokenizers~\citep{li2026back}. These developments underpin modern systems such as DALL-E2~\citep{ramesh2022DALLE2} and Imagen~\citep{saharia2022imagen}.

\subsection{Generated Image Detection}
Existing detectors mainly exploit generator artifacts or pretrained visual representations. Early GAN-era methods identify spatial, spectral, or model-specific traces, including CNN features, frequency artifacts, fingerprints, and neighboring-pixel statistics~\citep{wang2020cnnspot,frank2020frequency,zhang2019autogan,marra2019fingerprints,yu2019attributing,tan2024npr}. Because such cues do not always transfer reliably to diffusion-generated images~\citep{corvi2022detection,ricker2022towards}, later methods use features from pretrained vision-language models~\citep{ojha2023unifd,wang2026ppmclip}, combine semantic representations with low-level forensic artifacts~\citep{yan2024aide,tan2025c2pclip}, or exploit cross-layer transition discrepancies and compression-stable phase cues~\citep{yang2026ltd,li2026phase}.

Our work is most closely related to reconstruction-based detection. DIRE uses the error between an input and its diffusion reconstruction as the detection feature~\citep{wang2023dire}. Other methods reduce computational cost through timestep-specific or latent-space reconstruction errors~\citep{ma2023sedid,luo2024lare2}. AEROBLADE \citep{ricker2024aeroblade} instead exploits the autoencoder embedded in latent diffusion models, using its reconstruction error for training-free detection~\citep{ricker2024aeroblade}; DRCT uses reconstructed images to form contrastive training pairs and requires no reconstruction at inference time~\citep{chen2024drct}. FIRE \citep{chu2025fire} aims to improve detection robustness by using a frequency-guided reconstruction error. DID \citep{qi2026did} computes the difference between consecutive reconstruction errors to form a second-order signal, reducing variance when first-order reconstruction cues are weak. In contrast, FastDIRE aggregates intermediate noisy and denoised states along a short reconstruction trajectory, preserving informative reconstruction signals while reducing the number of diffusion steps.

\section{Preliminaries}
In this section, we briefly introduce the background necessary to motivate and present the proposed method.
\subsection{Deep Image Generation via Diffusion Models}
Diffusion probabilistic models originate from non-equilibrium thermodynamics, where a system is gradually driven from a structured, low-entropy state to a fully disordered, high-entropy (noise) state~\citep{sohl2015deep}. Generative sampling is then performed by learning the reverse of this process: starting from pure noise and gradually denoising, one can produce new observations such as images and video~\citep{ho2020denoising, ho2022video}. 

A diffusion model for image generation involves two processes. The first is the forward diffusion process, which gradually adds noise to an original, clean image $\bm{x}_0$. This produce a series of noisy images $\bm{x}_1, \ldots, \bm{x}_{T}$ where $T$ is the total number of forward steps and $\bm{x}_{t}$ is the noisy image at step $t$. $\bm{x}_{t}$ is defined as:
\begin{align*}
\bm{x}_t = \sqrt{\alpha_t}\,\bm{x}_{t-1} + \sqrt{1 -\alpha_t}\,\bm{\epsilon}_t.
\end{align*}
where $\alpha_1, \ldots, \alpha_T \in (0,1)$ are predefined schedule parameters, and $\bm{\epsilon}_t \sim \mathcal{N}(0, \bm{I})$. The reverse process aims to recover $\bm{x}_0$ by gradually denoising $\bm{x}_T$, one step at a time, using a trained neural network $\epsilon_\theta$ to predict the noise $\bm{\epsilon}_t$ added at each step. Once $\epsilon_\theta$ is trained, new samples can be drawn by starting from $\bm{x}_T \sim \mathcal{N}(0, \bm{I})$ and iterating the reverse step
\begin{align*}
\bm{x}_{t-1} = \frac{1}{\sqrt{\alpha_t}}\left(\bm{x}_t - \frac{1-\alpha_t}{\sqrt{1 - \bar{\alpha}_t}}\, \epsilon_{\theta}(\bm{x}_t, t)\right) + \sigma_t \bm{z},
\end{align*}
where $\bm{z} \sim \mathcal{N}(0, \bm{I})$ (with $\bm{z} = \bm{0}$ when $t=1$) and $\sigma_t$ controls the amount of stochasticity injected at each step.

\subsection{Diffusion Reconstruction Error}
\citet{wang2023dire} proposed the \underline{di}ffusion \underline{r}econstruction \underline{r}rror (DIRE) method to detect diffusion-generated images by leveraging a pretrained diffusion model $\epsilon_{\theta}$ to reconstruct an original input and measuring the gap between the input and its reconstruction. Its key premise is that diffusion-generated images tend to lie closer to the model's learned generative manifold and can therefore be reconstructed more accurately than real images. 

Specifically, DIRE is computed as follows: an input image $\bm{x}_0$ is inverted through $T$ forward steps to obtain a series of noisy images $\bm{x}_1, \ldots, \bm{x}_T$ where $\bm{x}_T$ is a complete noise and then reconstructed through $T$ reverse steps to obtain a series of denoised images: $\bm{x}_{T-1}', \ldots, \bm{x}_0'$. Specifically, DIRE performs the forward step in denoising diffusion implicit models \citep[DDIMs,][]{song2021ddim}:
\begin{equation}\label{eq:dire-forward}
\frac{\bm{x}_{t+1}}{\sqrt{\bar{\alpha}_{t+1}}}
=\frac{\bm{x}_{t}}{\sqrt{\bar{\alpha}_{t}}}
+\left(\sqrt{\frac{1-\bar{\alpha}_{t+1}}{\bar{\alpha}_{t+1}}}
-\sqrt{\frac{1-\bar{\alpha}_{t}}{\bar{\alpha}_{t}}}\right)
\epsilon_{\theta}(\bm{x}_t,t),
\end{equation}
where $\bar{\alpha}_{t} = \prod_{i=1}^{t}\alpha_i$, 
followed by the reverse denoising step in DDIMs:
\begin{equation}\label{eq:dire-backward}
\bm{x}_{t-1}=\sqrt{\frac{\bar{\alpha}_{t-1}}{\bar{\alpha}_{t}}} \bm{x}_{t} + \left(\sqrt{1-\bar{\alpha}_{t-1}} - \sqrt{\frac{\bar{\alpha}_{t-1}(1-\bar{\alpha}_{t})}{\bar{\alpha}_{t}}} \right) \epsilon_{\theta}(\bm{x}_t,t).
\end{equation}
Then, DIRE computes the pixel-wise absolute reconstruction error on the original-level image:
\begin{align*}
|\bm{x}_0-\bm{x}_0'|.
\end{align*}
A ResNet-50 faked-image detector $c_{\eta}$ is trained on the obtained reconstruction $|\bm{x}_0 - \bm{x}_0'|$ to distinguish real from generated images. 

At inference, DIRE needs to perform the same reconstruction error computation step, and use the trained detector $c_{\eta}$ to provide a decision. DIRE's default configuration uses $T=20$ steps in both forward and reverse process, and thus, requires $2T=40$ evaluations of $\epsilon_\theta$ per image.

\section{Methodology}\label{sec:method}
\subsection{Multi-level Diffusion Reconstruction Error}
Given an input image $\bm{x}_0$, the reconstruction process naturally produces a sequence of intermediate noisy states $(\bm{x}_1,\ldots,\bm{x}_N)$ and reconstructed states $(\bm{x}_{N-1}',\ldots,\bm{x}_0')$. As discussed above, DIRE detects AI-generated images using the diffusion reconstruction error $\bm{d}_0=|\bm{x}_0-\bm{x}_0'|$, which requires $2N$ evaluations of the diffusion model for each input.

\begin{figure}[!t]
\centering
\includegraphics[width=0.8\linewidth]{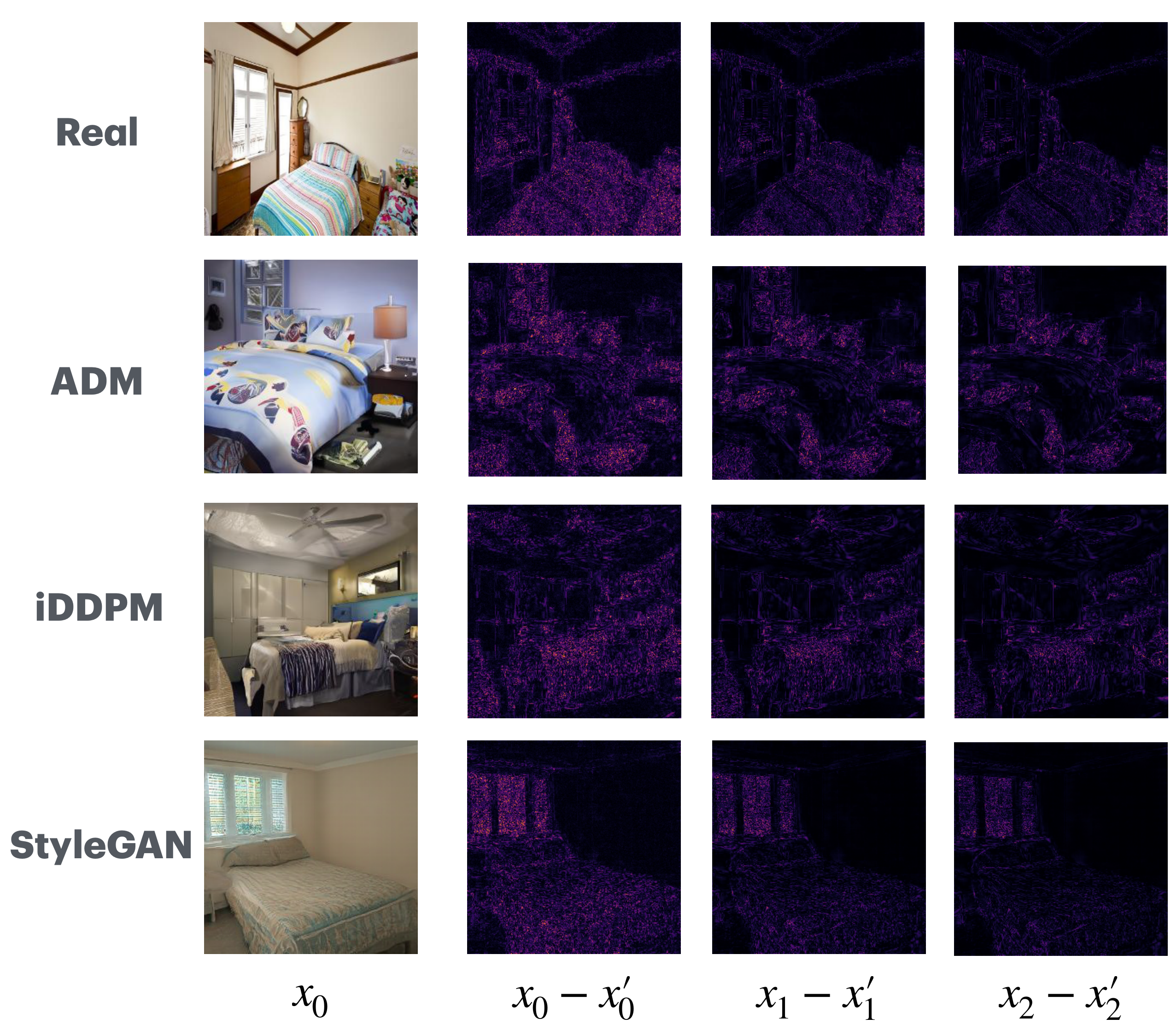}
\vspace*{-12pt}
\caption{Visualizations of input image (1\textsuperscript{st} column), the original-level reconstruction error $x_0-x_0'$ (2\textsuperscript{nd} column), the first-level reconstruction error $x_1-x_1'$ (3\textsuperscript{th} column), and the second-level reconstruction error $x_2-x_2'$ (4\textsuperscript{th} column). In these examples, the real image exhibits a denser and more spatially diffuse original-level reconstruction-error, whereas the generated images produce more localized, structure-aligned residuals concentrated around object boundaries and textured regions. $x_1 - x_1'$ and $x_2 - x_2'$ are smoother versions of the original-level reconstruction-error. Averaging across levels provides a more stable estimation on the expected original-level reconstruction-error.}
\label{fig:multi-level-error}
\end{figure}

The main motivation of our method is that intermediate states in the reconstruction process also provide complementary detection signals. Specifically, let
\[
\bm{d}_i=|\bm{x}_i-\bm{x}_i'|
\]
denote the reconstruction-error map at level $i$ (see Figure~\ref{fig:multi-level-error} for the visualizations of these errors when $N=3$). We aggregate the first $N$ multi-level error signals by taking their average:
\begin{equation}
\bar{\bm{d}}_T=\frac{1}{N}\sum_{i=0}^{N-1} \bm{d}_i. 
\end{equation}
The next subsection provides a bias--variance explanation for why this aggregation can improve upon using $\bm{d}_0$ alone.

\subsection{An Analytical Bias--Variance Illustration}\label{sec:bias-variance}
Let $\bm{\mu}_0=\mathbb{E}(\bm{d}_0)$ denote the mean original-level feature, where the expectation is taken over both the image and the noise used in the forward process. The feature $\bm{d}_0$ is an unbiased estimator of $\bm{\mu}_0$, but, as a single-sample estimator, it can have high variance. A multi-level reconstruction error need not be unbiased for the same target; write
\[
\mathbb{E}(\bm{d}_i)=\bm{\mu}_0+\bm{\gamma}_i, \qquad \bm{\gamma}_0=\bm{0},
\]
where $\bm{\gamma}_i$ is the systematic shift induced by noise level $i$. Define $\bm{\Sigma}_{ij}=\operatorname{Cov}(\bm{d}_i,\bm{d}_j)$. The following analytical illustration shows when multi-level aggregation may yield a more stable reconstruction-error feature.

When only the single-level error is considered, we have
\begin{align*}
\mathbb{E}\left\|\bm{d}_0-\bm{\mu}_0\right\|_2^2=\operatorname{tr}(\bm{\Sigma}_{00}),
\end{align*}
where $\operatorname{tr}(\cdot)$ denotes the matrix trace. Thus, the single-level feature $d_0$ is unbiased for $\bm{\mu}_0$, but its mean-squared error (MSE) contains the full sample-to-sample variation of the diffusion reconstruction error $\bm{d}_0$.

Next, consider the simplest multi-level estimator, $\bar{\bm{d}}_2=(\bm{d}_0+\bm{d}_1)/2$. Since $\mathbb{E}(\bm{d}_1)=\bm{\mu}_0+\bm{\gamma}_1$, its bias is $\bm{\gamma}_1/2$, while its MSE is
\begin{align*}
\mathbb{E}\left\|\bar{\bm{d}}_2-\bm{\mu}_0\right\|_2^2
={}\frac{1}{4}\left\|\bm{\gamma}_1\right\|_2^2 +\frac{1}{4}\operatorname{tr}(\bm{\Sigma}_{00}) \nonumber +\frac{1}{4}\operatorname{tr}(\bm{\Sigma}_{11})+\frac{1}{2}\operatorname{tr}(\bm{\Sigma}_{01}).
\end{align*}
Compared with the MSE of single-level reconstruction error, $\bar{d}_2$ has a smaller MSE when
\begin{equation}\label{eq:two-level-condition}
\left\|\bm{\gamma}_1\right\|_2^2
<3\operatorname{tr}(\bm{\Sigma}_{00}) - \operatorname{tr}(\bm{\Sigma}_{11}) - 2\operatorname{tr}(\bm{\Sigma}_{01}).
\end{equation}
This condition formalizes the bias--variance trade-off that can make multi-level aggregation beneficial. At an early noise level, $\bm{\gamma}_1$ may be small because $\bm{x}_1$ remains close to $\bm{x}_0$ and $\bm{x}_1'$ remains close to $\bm{x}_0'$; the lower panel of Figure~\ref{fig:comparison} provides an empirical illustration. Meanwhile, the variance terms may remain substantial. For example, suppose that $\operatorname{tr}(\bm{\Sigma}_{00})\approx\operatorname{tr}(\bm{\Sigma}_{11})$ and $\operatorname{tr}(\bm{\Sigma}_{01})\approx\rho\operatorname{tr}(\bm{\Sigma}_{00})$. The right-hand side of Equation~\eqref{eq:two-level-condition} is then approximately $2(1-\rho)\operatorname{tr}(\bm{\Sigma}_{00})$. The condition is therefore more likely to hold when the original-level feature has high variance and the shift introduced by the early noise level is modest. In summary, incorporating a second level may shift the target through $\bm{\gamma}_1$, but averaging remains beneficial when the resulting squared bias is outweighed by the reduction in variance.

\begin{figure}[!t]
\centering
\includegraphics[width=0.8\linewidth]{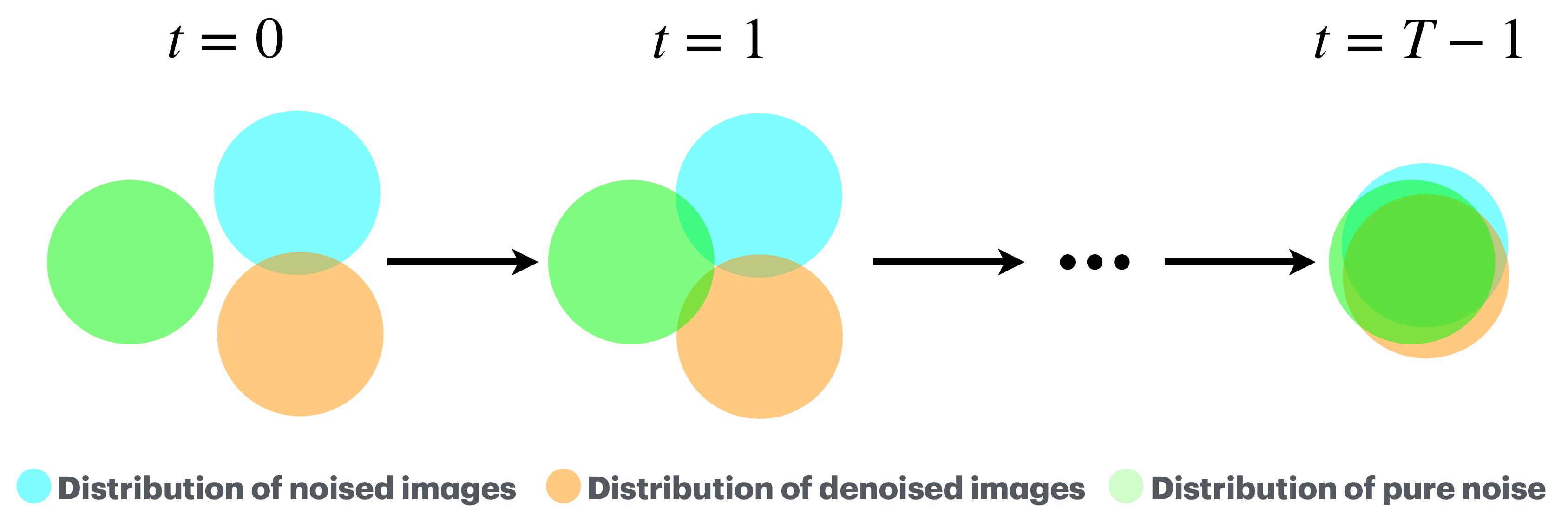}
\vspace*{-6pt}
\caption{Schematic illustration of the distribution of noisy images and denoised images when at different time $t$. When $t=0$, noisy images actually are the original images, its distribution slightly overlap to the denoised images (i.e., the final reconstruction image), but the overlap is small. This results a meaningful reconstruction error for detection. As we move to larger $t$, the overlap will increase, and particularly $t=T-1$, both the distribution of denoised and noise images largely overlap with the pure noise, and the reconstruction error is largely biased to the first construction error, provide marginal signal in detection.}
\label{fig:noise-level}
\end{figure}

This illustration also cautions against choosing an excessively large $N$ as it is associated with a larger $\gamma_i$ which would make the bias becomes the dominated term compared with variance. Actually, the magnitude of the bias is expect to increase with the level (see Figure~\ref{fig:noise-level} for a graphical illustration):
\begin{align*}
0=\|\bm{\gamma}_0\|_2 <\|\bm{\gamma}_1\|_2 <\|\bm{\gamma}_2\|_2 <\cdots.
\end{align*}
This is because, as the noise level $i$ increases, $\bar{\alpha}_i$ decreases, and $\bm{x}_i$ contains progressively less information from $\bm{x}_0$ and more Gaussian noise. The noisy image $\bm{x}_i$ therefore becomes less similar to the original image, and the level-$i$ reconstruction error $\bm{d}_i=|\bm{x}_i-\bm{x}_i'|$ is expected to deviate further from the original-level feature $\bm{d}_0=|\bm{x}_0-\bm{x}_0'|$. Thus, using too many levels can cause the bias to dominate the variance reduction, motivating the use of a small $N$.

\paragraph{From estimation error to classification error.} For class $c\in\{r,f\}$, let $\mu_c=\mathbb{E}[|\bm{d}_0|\mid c]$ and, following DIRE, $\mu_r>\mu_f$. For the classifier $\mathbb{I}(\widehat{d}\geq(\mu_r+\mu_f)/2)$ based on an estimated error statistic $\widehat{d}$, misclassifying an image from class $c$ implies $|\widehat{d}-\mu_c|\geq(\mu_r-\mu_f)/2$. By Markov's inequality,
\begin{align*}
\mathbb{P}(\text{misclassification}\mid c)\leq \frac{4\,\mathbb{E}[(\widehat{d}-\mu_c)^2\mid c]}{(\mu_r-\mu_f)^2}.
\end{align*}
A smaller class-conditional mean squared error therefore tightens this upper bound on the misclassification probability, which motivates aggregating reconstruction errors when the variance reduction outweighs the induced bias.

\subsection{The Proposed Method: FastDIRE}
The preceding analysis yields two practical implications on the multi-level construction errors:
\begin{itemize}[leftmargin=*]
\item Aggregating reconstruction errors across nearby noise levels can yield a more stable estimate of the mean original-level feature $\bm{\mu}_0$ when the variance reduction outweighs the level-specific bias. Because the aggregated reconstruction error is the key ingredient to the classifier, this more accurate reconstruction error is promising in improving detection.
\item Using an excessively large $N$ may degrade performance as the level-specific bias increases. A moderate $N$ also reduces the number of diffusion steps relative to the default DIRE configuration, thereby improving computational efficiency.
\end{itemize}

Motivated by the analytical observations, we propose the FastDIRE algorithm that leverages multi-level reconstruction error to detect fake images. FastDIRE proceeds as follows:
\begin{enumerate}[leftmargin=*]
\item \textbf{Closed-form forward steps:} For each $i=1,\ldots,N$, we directly sample an intermediate noisy image using the diffusion forward process:
\begin{equation}\label{eq:lare-forward}
\bm{x}_{i}=\sqrt{\bar{\alpha}_{i}}\,\bm{x}_0
+\sqrt{1-\bar{\alpha}_{i}}\,\bm{\epsilon},
\qquad \bm{\epsilon}\sim\mathcal{N}(\bm{0},\bm{I}).
\end{equation}
\item \textbf{Reverse denoising steps:} For each $i=0,\ldots,N-1$, we obtain $\bm{x}_i'$ by applying the one-step DIRE denoising update in Equation~\eqref{eq:dire-backward} to $\bm{x}'_{i+1}$. Particularly, $\bm{x}'_{N} = \bm{x}_{N}$. 
\item \textbf{Multi-level error features:} We compute the reconstruction error at multiple levels:
\begin{equation*}
\bm{d}_i=|\bm{x}_i-\bm{x}_i'|,\qquad i=0,\ldots,N-1.
\end{equation*}
\item \textbf{Classification using multi-level reconstruction errors:} We train the same ResNet classifier $c_{\eta}$ used in DIRE to perform classification:
\begin{align*}
\textup{FastDIRE}=c_\eta\left(\frac{1}{N}\sum_{i=0}^{N-1}\bm{d}_i\right).
\end{align*}
\end{enumerate}

We refer to the proposed method as ``FastDIRE'' because it accelerates DIRE in two ways:
\begin{itemize}[leftmargin=*]
\item First and most importantly, FastDIRE uses intermediate reconstruction errors that would otherwise be discarded. This allows it to use substantially fewer levels than the default $N=20$ DIRE configuration while retaining information from the reconstruction trajectory. In our experiments, $N=3$ achieves strong detection performance and yields a speedup of more than sixfold over DIRE.
\item Second, we adopt a closed-form forward step  inspired by LaRE$^2$~\citep{luo2024lare2}. This closed-form forward process replaces iterative DDIM inversion and reduces the number of diffusion-model evaluations from $2N$ to $N$, providing an additional factor-of-two speedup.
\end{itemize}
All remaining components follow DIRE, making FastDIRE straightforward to implement on top of an existing DIRE pipeline. Because FastDIRE retains the same reconstruction-error principle, it is designed to preserve DIRE's detection performance while reducing computation. This distinguishes FastDIRE from efficient alternatives such as LaRE$^2$ and SeDID, which construct a single reconstruction error at one selected timestep~\citep{luo2024lare2,ma2023sedid}.

\section{Experiments}
\subsection{Ablation Studies}
\begin{table*}[t]
\centering
\caption{Accuracy ($\%$) in the ablation studies, where the detectors are trained on real images from the LSUN Bedroom dataset and fake images generated by ADM. Avg. denotes the average accuracy across the five cross-generator settings. The best performance is highlighted in \textbf{bold}. DiffPG and MJ are abbreviations for Diffusion-ProjectedGAN and MidJourney, respectively. 
}
\label{tab:ablation}
\setlength{\tabcolsep}{6.0pt}
\begin{tabular}{lcc|c|cccccc}
\toprule 
& \multirow{2}{*}{$N$} & \multirow{2}{*}{UNet} & Same Gen. & \multicolumn{6}{c}{Cross Gen.} \\
\cmidrule(r){4-4}\cmidrule(l){5-10}
& & & ADM & DALL-E2 & DDPM & DiffPG & IDDPM & MJ & Avg. \\
\midrule
\multicolumn{10}{c}{\textit{Standard setting}} \\
\midrule
DDIMF &1       &  2        & \textbf{100.0} & 72.3  & 97.5  & 83.1  & \textbf{100.0} & 90.9  & 88.8 \\
DDIMF &2            &  4           & \textbf{100.0} & 76.7  & 99.6  & 58.6  & \textbf{100.0} & 91.0  & 85.2 \\
DDIMF &3            &  6       & \textbf{100.0} & 97.2  & \textbf{100.0} & 97.4  & \textbf{100.0} & 98.3  & 98.6 \\
DDIMF &4            &  8     & \textbf{100.0} & 96.5  & \textbf{100.0} & 98.9  & \textbf{100.0} & 99.3  & 98.9 \\
DDIMF &5            & 10          & \textbf{100.0} & \textbf{100.0} & \textbf{100.0} & \textbf{100.0} & \textbf{100.0} & \textbf{100.0} & \textbf{100.0} \\
\midrule
LLRE &1           & 1               & 50.1  & 33.4  & 43.5  & 50.1  & 50.1  & 9.2  & 37.3 \\
LLRE &2           & 2                & 85.2  & 80.7  & 83.3  & 85.1  & 84.4  & 74.2  & 81.5 \\
LLRE &3           & 3                & 99.8  & \textbf{100.0} & 99.9  & 99.9  & 99.9  & \textbf{100.0} & 99.9 \\
LLRE &4           & 4                & \textbf{100.0} & \textbf{100.0} & \textbf{100.0} & \textbf{100.0} & \textbf{100.0} & \textbf{100.0} & \textbf{100.0} \\
LLRE &5           &5                & \textbf{100.0} & \textbf{100.0} & \textbf{100.0} & \textbf{100.0} & \textbf{100.0} & \textbf{100.0} & \textbf{100.0} \\
\midrule
FastDIRE       &  1      & 1 &\textbf{100.0} & 72.7  & 99.5 & 85.8  & \textbf{100.0} & 91.2  & 89.8 \\
FastDIRE &2                         &  2            & \textbf{100.0} & 99.9  & \textbf{100.0} & \textbf{100.0} & \textbf{100.0} & \textbf{100.0} & \textbf{100.0} \\
FastDIRE &3                         &  3          & \textbf{100.0} & \textbf{100.0} & \textbf{100.0} & \textbf{100.0} & \textbf{100.0} & \textbf{100.0} & \textbf{100.0} \\
FastDIRE &4                         &  4           & \textbf{100.0} & \textbf{100.0} & \textbf{100.0} & \textbf{100.0} & \textbf{100.0} & \textbf{100.0} & \textbf{100.0} \\
FastDIRE &5                         &  5            & \textbf{100.0} & \textbf{100.0} & \textbf{100.0} & \textbf{100.0} & \textbf{100.0} & \textbf{100.0} & \textbf{100.0} \\
\midrule
DIRE
& -- & 40 
& \textbf{100.0} & \textbf{100.0} & \textbf{100.0}
& \textbf{100.0} & \textbf{100.0} & \textbf{100.0} & \textbf{100.0} \\
\bottomrule
\end{tabular}
\end{table*}

We conduct ablation studies to justify the implementation choices in FastDIRE, including the specific forward step and the selection of reconstruction-error levels. Each variant changes one design choice while keeping the remaining pipeline fixed:
\begin{itemize}[leftmargin=*]
\item \textit{DDIM forward (\underline{DDIMF}).} We replace the closed-form forward process with the DDIM forward step in Equation~\eqref{eq:dire-forward}, which requires one U-Net evaluation per step. We denote this variant by DDIMF. Comparing this variant with FastDIRE evaluates the effectiveness of the closed-form forward pass.
\item \textit{Late-level reconstruction errors (\underline{LLRE}).} The default DIRE pipeline typically uses $T=20$ steps. Instead of extracting the first $N$ reconstruction-error maps, this variant uses the last $N$ maps:
\begin{equation*}
\bm{d}_i=|\bm{x}_i-\bm{x}_i'|,\qquad i=T-N,\ldots,T-1.
\end{equation*}
We denote this variant by LLRE. Comparing it with FastDIRE tests whether early-level reconstruction errors provide more useful detection signals than late-level reconstruction errors.
\end{itemize}
For a controlled comparison, all variants use:
\begin{itemize}[leftmargin=*]
\item the same pretrained LSUN Bedroom U-Net $\epsilon_{\theta}$ from OpenAI's guided-diffusion repository\footnote{\url{https://github.com/openai/guided-diffusion}}, with a DDIM schedule comprising 20 evenly spaced timesteps; and
\item the same ResNet-50 initialization, training data, and optimization configuration for learning $c_{\eta}$.
\end{itemize}
We also vary $N$ over a \textit{moderate} range to quantify the trade-off between detection accuracy and computational cost. Increasing $N$ in this range incorporates reconstruction signals from more noise levels but requires additional diffusion-model evaluations. This analysis also helps identify a suitable value of $N$ for the subsequent experiments.

\paragraph{Data generation process.} Following the protocol of \citet{wang2023dire}, we train each detector on 40{,}000 real images from the LSUN Bedroom dataset~\citep{yu2015lsun} and 40{,}000 images generated by the Ablated Diffusion Model~\citep[ADM, ][]{dhariwal2021diffusion}. For evaluation, each test set contains 1{,}000 real LSUN Bedroom images and up to 1{,}000 generated images(500 for DALL-E2, 768 for DDPM and 100 for MidJourney). We consider ADM as the seen generator and evaluate the detectors on five unseen generators: DALL-E2~\citep{ramesh2022DALLE2}, DDPM~\citep{ho2020denoising}, Diffusion-ProjectedGAN~\citep{wang2023diffusiongan}, IDDPM~\citep{nichol2021improved}, and MidJourney~\citep{midjourney2022}. This protocol separates performance on the training generator from generalization across generator architectures. Following the official DIRE implementation, each reconstruction-error map is saved in the file format of its source image, that is, as JPEG for real photographs and as PNG for generated images.

\paragraph{Evaluation criteria.} We report detection quality using classification accuracy on real and fake images and, where stated, the area under the ROC curve (AUROC), which does not depend on the decision threshold. We measure computational cost by the number of U-Net evaluations, which is the bottleneck of the computation~\citep{luo2024lare2, qi2026did}, and by the measured wall-clock time and peak GPU memory of the complete detector (Table~\ref{tab:runtime}).

\paragraph{Results.} Table~\ref{tab:ablation} provides the following observations:
\begin{itemize}[leftmargin=*]
\item Compared with DDIMF, FastDIRE requires fewer U-Net evaluations and therefore achieves substantial computational savings. In addition, FastDIRE typically performs better with the closed-form forward step, particularly when the generator used for the test dataset differs from that used for the training dataset. This result suggests that the proposed forward pass is more robust to the choice of generator.
\item LLRE performs poorly, particularly when it uses only the latest reconstruction error. This result suggests that the noisy input at the final forward step contains little detection signal because it approaches white noise. This finding indicates that using early reconstruction errors, as in DIRE, is more likely to yield superior performance.
\item Finally, comparing the FastDIRE results at $N=1$ and $N=2$ shows that using multi-level reconstruction errors improves upon using a single-level reconstruction error. When $N=3$, the prediction accuracy of FastDIRE already reaches 100\%, so increasing $N$ further is unnecessary. Therefore, we fix $N$ at 3 in the subsequent experiments. Under this setup, FastDIRE is $13.3\times$ faster than DIRE in extracting the reconstruction-error feature (Table~\ref{tab:runtime}).
\end{itemize}

\subsection{Comparison with Existing Methods}
We compare FastDIRE with \textit{twelve} representative detectors, listed in alphabetical order: (i) AEROBLADE~\citep{ricker2024aeroblade}, (ii) AIDE~\citep{yan2024aide}, (iii) C2P-CLIP~\citep{tan2025c2pclip}, (iv) CNNSpot~\citep{wang2020cnnspot}, (v) DID~\citep{qi2026did}, (vi) DIRE \citep{wang2023dire}, (vii) DRCT~\citep{chen2024drct}, (viii) FIRE~\citep{chu2025fire}, (ix) LaRE$^2$~\citep{luo2024lare2}, (x) NPR~\citep{tan2024npr}, (xi) SeDID~\citep{ma2023sedid}, and (xii) UniFD~\citep{ojha2023unifd}. Because public training implementations are available for the training-based methods, we train each of them using our training, validation and test splits; AEROBLADE is training-free. Some methods also provide pretrained checkpoints, which we evaluate when available. For AIDE and DRCT, we additionally report faithful reproductions (AIDE$^{*}$ trained on the full training split and DRCT$^{*}$ trained with its paired diffusion-reconstruction path) alongside the reduced variants. Checkpoint-based, reduced and faithful variants are reported separately to avoid confusion.

\paragraph{Same-domain setting.} We first consider the setting in which both the training and test datasets contain bedroom images. To simplify the setup, we adopt the same experimental configuration as in the ablation studies. The results for all methods are presented in Table~\ref{tab:compare-cross-generator}.

In this setting, DIRE and FastDIRE outperform the baselines, with both achieving perfect classification performance. Among the baselines, the AIDE$^{*}$ and DID achieve the highest accuracy. Notably, FastDIRE is generally superior to LaRE$^2$, an alternative method designed to accelerate DIRE. This may be because FastDIRE preserves DIRE's reconstruction-error mechanism, which achieves perfect detection in this setting, whereas the feature constructed by LaRE$^2$ at its selected timestep may not provide such a strong detection signal. With an alternative reconstruction U-Net (the unconditional ImageNet $256\times256$ ADM checkpoint~\citep{dhariwal2021diffusion}), FastDIRE remains as accurate as DIRE in this setting (see the supplementary material), so its performance is not tied to the original reconstruction model.
\begin{table*}[!t]
\centering
\caption{Comparison with baselines when both the training and test datasets contain bedroom images. $^{\dagger}$: evaluated with a pretrained checkpoint; $^{*}$: full $40\text{K}+40\text{K}$ training split; DRCT$^{*}$: with its paired diffusion-reconstruction training path. DRCT without a mark is trained without reconstructed images. C2P-CLIP provides two checkpoints, distinguished by subscripts.}\label{tab:compare-cross-generator}
\vspace*{-8pt}
\setlength{\tabcolsep}{6.0pt}
\begin{tabular}{l|c|cccccc}
\toprule 
& Same Gen. & \multicolumn{6}{c}{Cross Gen.} \\
\cmidrule(r){2-2}\cmidrule(l){3-8}
& ADM & DALL-E2 & DDPM & DiffPG & IDDPM & MJ & Avg. \\
\midrule
AIDE$^{\dagger}$                    & 86.9 & 70.3 & 88.4 & 90.5 & 83.0 & 99.8 & 86.4 \\
C2P-CLIP$^{\dagger}_{1}$    & 62.8 & 67.5 & 71.6 & 83.0 & 80.0 & 91.2 & 78.7 \\
C2P-CLIP$^{\dagger}_{2}$    & 64.2 & 91.3 & 68.1 & 90.5 & 66.8 & 87.4 & 80.8 \\
\midrule
{AEROBLADE} & {67.2} & {82.4} & {59.9} & {47.3} & {56.0} & {73.8} & {63.9} \\
{AIDE$^{*}$} & {99.9} & {\textbf{100.0}} & {\textbf{100.0}} & {99.9} & {\textbf{100.0}} & {98.6} & {99.7} \\
C2P-CLIP                            & 75.0 & 97.5 & 56.6 & \textbf{100.0} & 72.9 & 99.9 & 85.4 \\
CNNSpot                             & 98.8 & 96.4 & 96.3 & 64.9 & 99.1 & 90.9 & 89.5 \\
{DID} & {\textbf{100.0}} & {\textbf{100.0}} & {99.9} & {98.2} & {\textbf{100.0}} & {\textbf{100.0}} & {99.6} \\
DIRE
& \textbf{100.0} & \textbf{100.0} & \textbf{100.0}
& \textbf{100.0} & \textbf{100.0} & \textbf{100.0} & \textbf{100.0} \\
DRCT                                & 99.9 & 99.2 & 91.3 & 73.9 & 99.9 & 91.3 & 91.1 \\
{DRCT$^{*}$} & {99.5} & {99.0} & {97.2} & {78.8} & {99.5} & {98.5} & {94.6} \\
{FIRE} & {99.9} & {99.9} & {68.8} & {55.8} & {99.9} & {\textbf{100.0}} & {84.9} \\
LaRE$^2$                            & \textbf{100.0} & 85.9 & 85.8 & 85.4 & \textbf{100.0} & 92.0 & 89.8 \\
NPR                                 & 99.8 & 99.9 & 99.8 & 97.8 & 99.9 & 99.8 & 99.4 \\
{SeDID} & {\textbf{100.0}} & {82.8} & {59.2} & {66.4} & {\textbf{100.0}} & {97.8} & {81.2} \\
UniFD                               & 91.0 & 89.9 & 86.8 & 96.7 & 96.4 & 91.2 & 92.2 \\
\midrule
FastDIRE 
& \textbf{100.0} & \textbf{100.0} & \textbf{100.0}
& \textbf{100.0} & \textbf{100.0} & \textbf{100.0} & \textbf{100.0} \\
\bottomrule
\end{tabular}
\end{table*}

\paragraph{Cross-domain setting.}
We next evaluate whether detectors generalize to different visual domains under two test settings. First, to isolate domain shift, we use the same generator for the training and test datasets. Specifically, the real images in the test dataset come from ImageNet~\citep{deng2009imagenet}, and the fake images are generated by ADM. Second, to evaluate simultaneous domain and generator shifts, we evaluate each detector using real images from CelebA-HQ~\citep{karras2018progressive} and fake images generated by four unseen diffusion models: Stable Diffusion v2~\citep[SDv2,][]{rombach2022ldm}, DALL-E2, DeepFloyd IF~\citep{deepfloyd2023if}, and MidJourney. The training data instead follow the first setting. We adopt the evaluation criteria used in the ablation study.

The results in Table~\ref{tab:crossdataset} show that DIRE is the strongest baseline for detecting images across domains, both when only the domain shifts and when both the domain and generator shift. Its prediction accuracy is typically higher than 97\%. Interestingly, FastDIRE improves upon DIRE, possibly because it averages multi-level reconstruction errors. This averaging may reduce variance, making FastDIRE more robust than DIRE under domain shift.
\begin{table}[htbp]
\centering
\caption{Comparison with baselines under the cross-dataset evaluation setting. Avg. denotes the average accuracy across the CelebA-HQ generators. Marks as in Table~\ref{tab:compare-cross-generator}.}
\vspace*{-8pt}
\label{tab:crossdataset}
\setlength{\tabcolsep}{1.5pt}
\begin{tabular}{lc|ccccc}
\toprule
 & ImageNet & \multicolumn{5}{c}{CelebA-HQ} \\
\cmidrule{2-7}
 & ADM & DALL-E2 & DFIF & MJ & SDv2 & Avg. \\
\midrule
AIDE$^{\dagger}$          & {93.8} & {87.5}  & {97.5}  & {99.0}  & {99.5}  & {95.9} \\
C2P-CLIP$^{\dagger}_{1}$  & 60.4 & 57.5  & 79.1  & 77.4  & 78.8  & 73.2 \\
C2P-CLIP$^{\dagger}_{2}$  & 80.9 & 70.5  & 77.2  & 59.8  & 77.9  & 71.4 \\
\midrule
{AIDE$^{*}$}          & {98.3} & {99.1}  & {82.2}  & {92.0}  & {99.3}  & {93.2} \\
C2P-CLIP                  & 88.3 & 47.0  & 59.9  & 27.7  & 58.0  & 48.2 \\
CNNSpot                   & 48.2 & 95.9  & 83.9  & 96.0  & 88.9  & 91.2 \\
DIRE                      & 98.4 & 97.7  & 97.5  & 96.9  & 98.2  & 97.6 \\
DRCT                      & {58.9} & {77.1}  & {55.9}  & {90.0}  & {73.7}  & {74.2} \\
{DRCT$^{*}$}          & {87.5} & {56.1}  & {65.2}  & {36.2}  & {63.7}  & {55.3} \\
LaRE$^2$                  & 97.8 & 64.1  & 93.4  & 84.5  & 82.7  & 81.2 \\
NPR                       & 86.9 & 58.9  & 66.1  & 42.9  & 69.2  & 59.3 \\
UniFD                     & 36.3 & 68.3  & 55.2  & 90.6  & 59.7  & 68.5 \\
\midrule
FastDIRE & \textbf{100.0}  & \textbf{100.0}  & \textbf{100.0}  & \textbf{100.0}  & \textbf{100.0}  & \textbf{100.0} \\
\bottomrule
\end{tabular}
\end{table}

\subsection{Robustness to Image Perturbations}\label{sec:robustness}

We evaluate robustness to Gaussian blur and JPEG compression, two common postprocessing operations in synthetic-image detection~\citep{wang2020cnnspot}. We apply each perturbation only to the raw test images and leave the training data unchanged. For Gaussian blur, we consider the noise with standard deviations $s\in\{1,2,3\}$, where a larger $s$ corresponds to a stronger perturbation; for JPEG compression, we use quality factors $q\in\{65,30\}$, where a smaller $q$ corresponds to a stronger perturbation. For consistency, we adopt the same-domain setting described above. Each perturbation is applied to the test images of all six same-domain generators, and the unperturbed column of Table~\ref{tab:robust_acc} reports the average accuracy over these six test sets, computed with the same checkpoints as Table~\ref{tab:compare-cross-generator}. We evaluate FastDIRE and all baselines from the preceding comparison under the same perturbation levels.

Table~\ref{tab:robust_acc} reports the results under the two perturbations. As shown in the table, our method is robust to both Gaussian blur and JPEG compression: its performance does not decline as the perturbation strength increases, whereas the performance of DIRE declines slightly in some cases. And thus, FastDIRE still outperforms various baselines under image perturbation settings. We attribute this robustness to the use of multi-level reconstruction errors. Averaging these errors reduces fluctuations induced by the perturbations and thus improves the robustness of DIRE.
\begin{table}[htbp]
\centering
\caption{Sensitivity analysis on detectors' accuracy on image perturbations. No. Pert: no perturbation, averaged over the six same-domain test sets of Table~\ref{tab:compare-cross-generator}. Marks as in Table~\ref{tab:compare-cross-generator}.}\label{tab:robust_acc}
\vspace*{-8pt}
\setlength{\tabcolsep}{2.4pt}
\begin{tabular}{lc|ccc|cc}
\toprule
\multirow{2}{*}{} & \multirow{2}{*}{No. Pert}
& \multicolumn{3}{c|}{Blur} & \multicolumn{2}{c}{JPEG} \\
& & $s$=1 & $s$=2 & $s$=3 & $q$=65 & $q$=30 \\
\midrule
AIDE$^{\dagger}$                    & 86.5 & 95.4 & 66.5 & 44.9 & 61.9 & 62.5 \\
C2P-CLIP$^{\dagger}_{1}$    & 76.0 & 72.2 & 76.3 & 70.4 & 70.6 & 65.9 \\
C2P-CLIP$^{\dagger}_{2}$    & 78.1 & 42.3 & 45.6 & 44.7 & 53.9 & 67.6 \\
\midrule
{AIDE$^{*}$}                    & {99.7} & {99.5} & {88.7} & {65.4} & {63.0} & {65.9} \\
C2P-CLIP                            & 83.6 & 84.3 & 42.8 & 39.2 & 60.6 & 49.4 \\
CNNSpot                             & 91.1 & 92.4 & 95.1 & 95.1 & 86.6 & 77.3 \\
DIRE                                & \textbf{100.0} & \textbf{100.0} & \textbf{100.0} & 99.9 & 99.9 & \textbf{100.0} \\
DRCT                                & 92.6 & 96.0 & 96.8 & 92.2 & 62.9 & 61.5 \\
{DRCT$^{*}$}                    & {95.4} & {94.2} & {92.2} & {72.6} & {89.1} & {88.7} \\
LaRE$^2$                            & 91.5 & 85.9 & 89.6 & 94.3 & 61.6 & 61.0 \\
NPR                                 & 99.5 & 74.3 & 42.7 & 40.9 & 62.6 & 61.2 \\
UniFD                               & 92.0 & 57.2 & 45.3 & 44.5 & 75.3 & 79.4 \\
\midrule
FastDIRE   & \textbf{100.0} & \textbf{100.0} & \textbf{100.0} & \textbf{100.0} & \textbf{100.0} & \textbf{100.0} \\
\bottomrule
\end{tabular}
\vspace*{-12pt}
\end{table}

\subsection{Contribution of Multi-Level Aggregation}\label{sec:multilevel}
To isolate the effect of aggregation, we fix $N=3$, the forward process, the U-Net and the classifier training, compute $\bm{d}_0,\bm{d}_1,\bm{d}_2$ from the same reconstruction trajectory, and train classifiers either on the final reconstruction error $\bm{d}_0$ or on the multi-level average $(\bm{d}_0+\bm{d}_1+\bm{d}_2)/3$. We use two settings: the standard setting of Table~\ref{tab:ablation}, and a more challenging setting in which the error maps of both real and generated images are stored as lossless PNG, so that the storage format carries no information about the label. Table~\ref{tab:multilevel} reports accuracy and AUROC averaged over three training seeds. In the standard setting both features reach (nearly) perfect detection. In the challenging setting, accuracy is no longer near perfect, and the multi-level average improves upon the final reconstruction error on every test group in both accuracy and AUROC.

\begin{table}[htbp]
\centering
\caption{Final reconstruction error ($\bm{d}_0$) versus multi-level average ($N=3$, same trajectory). Accuracy (Acc.) and AUROC (\%), mean over three seeds. xGen5 and CelebA4 average the five cross generators and the four CelebA-HQ generators. Standard: setting of Table~\ref{tab:ablation}; Challenging: both classes' error maps stored as PNG.}
\label{tab:multilevel}
\vspace*{-8pt}
\setlength{\tabcolsep}{4.0pt}
\begin{tabular}{ll|cccc}
\toprule
Metric & Feature & ADM & xGen5 & CelebA4 & ImageNet \\
\midrule
\multicolumn{6}{c}{\textit{Standard}} \\
\midrule
\multirow{2}{*}{Acc.}  & $\bm{d}_0$  & 100.0 & 100.0 & 100.0 & 99.9  \\
                       & Multi-level & 100.0 & 100.0 & 100.0 & 100.0 \\
\multirow{2}{*}{AUROC} & $\bm{d}_0$  & 100.0 & 100.0 & 100.0 & 100.0 \\
                       & Multi-level & 100.0 & 100.0 & 100.0 & 100.0 \\
\midrule
\multicolumn{6}{c}{\textit{Challenging}} \\
\midrule
\multirow{2}{*}{Acc.}  & $\bm{d}_0$  & 96.0 & 83.6 & 63.2 & 68.3 \\
                       & Multi-level & \textbf{98.0} & \textbf{86.4} & \textbf{70.2} & \textbf{71.7} \\
\multirow{2}{*}{AUROC} & $\bm{d}_0$  & 99.4 & 89.7 & 86.5 & 76.1 \\
                       & Multi-level & \textbf{99.8} & \textbf{92.9} & \textbf{89.9} & \textbf{79.6} \\
\bottomrule
\end{tabular}
\vspace*{-12pt}
\end{table}

\subsection{Sensitivity Analysis on Alternative Reconstruction Checkpoint}
\label{sup:unet_swap}
We replace the LSUN Bedroom U-Net with the unconditional ImageNet $256\times256$ ADM checkpoint~\citep{dhariwal2021diffusion} for both DIRE and FastDIRE, keeping all other settings of Table~2 of the main paper. Table~\ref{tab:unet_swap} shows that FastDIRE remains as accurate as DIRE, so its performance is not tied to the original U-Net reconstruction model.

\begin{table}[h]
\centering
\small
\caption{Accuracy (\%) with the ImageNet $256\times256$ ADM U-Net as the reconstruction model. Same Gen.: ADM; Cross Gen.: DALL-E2, DDPM, Diffusion-ProjectedGAN (DiffPG), iDDPM, Midjourney (MJ).}
\label{tab:unet_swap}
\setlength{\tabcolsep}{3pt}
\begin{tabular}{l|c|cccccc}
\toprule
& Same Gen. & \multicolumn{6}{c}{Cross Gen.} \\
\cmidrule(r){2-2}\cmidrule(l){3-8}
& ADM & DALL-E2 & DDPM & DiffPG & IDDPM & MJ & Avg. \\
\midrule
DIRE     & 100.0 & 100.0 & 100.0 & 99.9  & 100.0 & 100.0 & 100.0 \\
FastDIRE & 100.0 & 100.0 & 100.0 & 100.0 & 100.0 & 100.0 & 100.0 \\
\bottomrule
\end{tabular}
\end{table}

\subsection{Runtime and Memory}\label{sec:runtime}
We time both detectors end to end, from image file to score, on one NVIDIA GH200 GPU with the same U-Net, DDIM schedule and batch size (8), over all 10{,}368 images of the six same-domain test sets. FastDIRE reduces feature-extraction time by $13.3\times$ and the total detection time by $13.0\times$, while its peak GPU memory is comparable to that of DIRE (Table~\ref{tab:runtime}).

\begin{table}[htbp]
\centering
\caption{Average wall-clock time per image (ms) and peak GPU memory (GB).}
\label{tab:runtime}
\vspace*{-8pt}
\setlength{\tabcolsep}{3.0pt}
\begin{tabular}{l|ccc|c}
\toprule
 & Feature extraction & Classifier & Total & Peak memory \\
\midrule
DIRE (40 U-Net calls)    & 575.4 & 1.03 & 576.4 & 4.61 \\
FastDIRE (3 U-Net calls) & 43.2  & 0.99 & 44.2  & 4.63 \\
\midrule
Speed-up & $13.3\times$ & -- & $13.0\times$ & -- \\
\bottomrule
\end{tabular}
\vspace*{-12pt}
\end{table}

\section{Conclusion and Discussion}
In this paper, we introduce the concept of multi-level diffusion reconstruction error, which generalizes the reconstruction error used in DIRE. We show that multi-level reconstruction errors target the same quantity as DIRE but may reduce its variance at the cost of a small bias. Motivated by this bias--variance trade-off, we propose FastDIRE, which uses a moderate number of reconstruction levels to reduce the computational complexity of DIRE while maintaining its detection performance. Empirically, our results indicate that FastDIRE significantly accelerates DIRE by reducing the number of U-Net evaluations from 40 to 3 while preserving its empirical performance. 

Beyond the number of U-Net evaluations, our wall-clock measurements confirm a $13\times$ end-to-end speed-up at comparable peak memory. As DIRE has various advanced variants \citep[e.g.,][]{chu2025fire, qi2026did}, extending multi-level reconstruction errors to these methods could be a promising direction for accelerating them.

\bibliographystyle{plainnat}
\bibliography{references}

\newpage
\appendix
\section{Experimental Details}
\subsection{Data}
\label{sup:fastdire_data}

The FastDIRE experiments are conducted entirely on LSUN-Bedroom data drawn from the official DIRE repository~\citep{wang2023dire}. The goal is to understand how varying the reconstruction budget $N$ affects the information we can get from the reconstruction signal, evaluated under the same cross-generator, robustness and cross-dataset protocol established by the original DIRE paper.
\\
\begin{itemize}[leftmargin=*]
    \setlength{\itemsep}{1.5em}
    \item \textbf{Reconstruction model.} Every reconstruction in our method uses the class-unconditional ADM model trained on LSUN-Bedroom (\texttt{lsun\_bedroom.pt}), available from the OpenAI \texttt{guided-diffusion} model zoo. The U-Net weights in this checkpoint are never updated; the same frozen model is used to reconstruct images from every generator and at every value of $N$.

    \item \textbf{Train/val split.} Reconstructions for training and validation are generated from the \texttt{lsun\_adm} partition of LSUN-Bedroom (bedroom photographs paired with ADM-generated counterparts), following the same data division as the official DIRE benchmark.

    \item \textbf{Cross generator test set.} The test set pairs real LSUN-Bedroom photographs against synthetic images from six different generators, all sourced from the official DIRE repository: ADM, DALL-E2, DDPM, Diffusion-ProjectedGAN, iDDPM, and Midjourney.

    \item \textbf{Cross dataset test sets.} Two additional test collections from the same repository are included: one built on CelebA-HQ (with synthetic images from SDv2, DALL-E2, DFIF, and Midjourney) and one based on ImageNet (with fakes from ADM).

    \item \textbf{Robustness test images.} Robustness is measured by perturbing the test images of all six same-domain generators (ADM, DALL-E2, DDPM, Diffusion-ProjectedGAN, iDDPM and Midjourney) with Gaussian blur ($\sigma \in \{1,2,3\}$) or JPEG compression (quality $\in \{65,30\}$). For reconstruction-based detectors the perturbation is applied before reconstruction, so the U-Net operates on the perturbed image rather than the original clean image. The unperturbed column reports the average over the six test sets, using the same checkpoints as Table~2 of the main paper.

    \item \textbf{Error-map storage.} Following the official DIRE implementation, each error map is saved in the file format of its source image (JPEG with quality 95 for real photographs, PNG for generated images). In the challenging setting of the multi-level analysis in the main paper, the error maps of both classes are saved as lossless PNG; everything else is unchanged.
\end{itemize}

\paragraph{Split integrity.} We compared the MD5 hashes of all raw image files across the training, validation and test splits and found no duplicated file. The data splits and our implementation will be released so that the separation can be checked independently.

\subsection{Baseline Implementation Details}
\label{sup:fastdire_baselines}

All baselines are retrained on the same LSUN-Bedroom split (real photographs plus
ADM-generated fakes) used for the FastDIRE ablation. Deviations from the original recipe are described explicitly.

\paragraph{AIDE.} We take the official architecture and training
configuration~\citep{yan2024aide} with only one deviation: due to the cost of the ConvNeXt-XXL
backbone we train on a smaller $5\text{K}+5\text{K}$ subset rather than the full
$40\text{K}+40\text{K}$ data. These rows are marked $^{\ddagger}$; $^{\dagger}$ always denotes evaluation with a released pretrained checkpoint. We additionally train AIDE on the full $40\text{K}+40\text{K}$ training split with the same recipe (ProGAN checkpoint as initialisation, batch size 32, base learning rate $10^{-4}$, 20 epochs with 2 warm-up epochs, best validation epoch), reported as AIDE$^{*}$.

\paragraph{C2P-CLIP.} We follow the architecture and training
recipe~\citep{tan2025c2pclip}: a CLIP ViT-L/14 vision encoder (text branch
discarded) with a linear classification head, fine-tuned by LoRA adapters
in the vision encoder's attention projections. LoRA is used during training; at inference the model reduces to the plain vision-encoder-plus-head
architecture, and no adapter modules present. We additionally evaluate the
two checkpoints, trained under the ForenSynths
protocol~\citep{wang2020cnnspot} and the GenImage
protocol~\citep{zhu2023genimage}, denoted C2P-CLIP$^\dagger_{1}$ and
C2P-CLIP$^\dagger_{2}$.

\paragraph{CNNSpot.} We follow Wang~et~al.~\citep{wang2020cnnspot} exactly.

\paragraph{DRCT.} We use the official ConvNeXt-Base classifier and training
script~\citep{chen2024drct} with one deviation: DRCT's contribution requires
paired diffusion-reconstructed training images and are not available for our
LSUN-Bedroom split. The row DRCT trains this classifier via the standard binary classification path. For DRCT$^{*}$, we reproduce DRCT's paired-reconstruction path: every real and generated training image is reconstructed with the Stable Diffusion inpainting model (empty mask and prompt, 50 steps, guidance scale 7.5), and the classifier is trained on real images versus generated, reconstructed-real and reconstructed-generated images with DRCT's combination of cross-entropy and contrastive loss ($\alpha=0.3$), AdamW, learning rate $10^{-4}$, 17 epochs.

\paragraph{LaRE$^2$.} We use the LaRE$^2$ implementation and its
\texttt{CLipClassifierWMapV6}~\citep{luo2024lare2}: a CLIP RN50 backbone
classifying the latent noise-prediction error of a frozen Stable Diffusion v1.5
model. LaRE$^2$'s original protocol conditions the noise prediction on a
per-image class-name prompt, following the ImageNet-style categories used in
GenImage~\citep{zhu2023genimage}. Here we substitute a fixed prompt, "a photo of a bedroom," for every image.

\paragraph{NPR.} We follow the official NPR specification~\citep{tan2024npr} with one
deviation: we initialise all layers except
\texttt{conv1} and the output head from the ImageNet-pretrained ResNet-50 checkpoint.
NPR's non-standard input transform is incompatible with the pretrained \texttt{conv1}
weights, and therefore that layer must be randomly initialised; we extend this to the head for
consistency with the other retrained baselines.

\paragraph{UniversalFakeDetect (UniFD).} We follow the official
protocol~\citep{ojha2023unifd}.

\paragraph{AEROBLADE.} AEROBLADE is training-free; we use the official implementation~\citep{ricker2024aeroblade} on the same test sets. 

\paragraph{DID.} We use the official implementation~\citep{qi2026did} and train it on the same training, validation and test splits as FastDIRE. 

\paragraph{FIRE.} We use the official implementation~\citep{chu2025fire} and train it on the same training, validation and test splits as FastDIRE. 
\paragraph{SeDID.} We use the official implementation~\citep{ma2023sedid} and train it on the same training, validation and test splits as FastDIRE. 

\subsection{Hardware setting}
All experiments were run on NVIDIA GH200 Grace Hopper Superchip (96\,GB HBM3), 6 ARM Neoverse V2 CPU cores, and 20\,GB RAM per job. 

\section{Implementation Details}\label{sup:fastdire_exp}

We report accuracy (ACC) for comparability with prior work and, for the multi-level analysis, the area under the ROC curve (AUROC). Each result utilizing either the best-validation checkpoint (via early stopping) or the latest epoch checkpoint.

The image is corrupted analytically via the diffusion forward marginal $x_t = q(x_0, t;\varepsilon) = \sqrt{\bar\alpha_t}\,x_0 + \sqrt{1-\bar\alpha_t}\,\varepsilon$, requiring no U-Net calls. For a given budget $N$ and noise index $i$, two corrupted versions $x_{t_i}$ and $x_{t_{i+1}}$ are formed from the same noise tensor $\varepsilon$.
Each variant in the paper uses a trained ResNet-50 classifier fit on the \texttt{lsun\_adm} features only, then evaluated without retraining on all other test sets. We follow the official DIRE training recipe: Adam optimiser, batch size $64$, up to $100$ epochs, early stopping on validation loss with patience $10$.

\paragraph{Runtime measurement.} Both detectors use the same LSUN Bedroom U-Net (FP16), DDIM schedule with 20 timesteps, ResNet-50 classifier (FP32) and batch size 8, on one NVIDIA GH200 GPU. Each batch is timed from loading the images to the classifier output, with GPU synchronisation, over all 10{,}368 images of the six same-domain test sets after three warm-up batches; error maps are passed to the classifier in memory. U-Net calls are counted inside the network (3 per image for FastDIRE, 40 for DIRE).

\subsection{Classifier Architecture and Training Details}\label{sup:fastdire_nondeterminism}

\paragraph{ResNet-50 structure and initialization.}
The binary classifier is a ResNet-50~\citep{he2016deep} with a stem ($7{\times}7$ conv, BN, max-pool), four residual stages of Bottleneck blocks, global average-pool, and a fully-connected output head. Table~\ref{tab:resnet50_params} lists every component with its parameter count and initialisation source.

\begin{table*}[!t]
\centering
\caption{%
ResNet-50 parameter inventory for the FastDIRE classifier.
The backbone ($23{,}508{,}032$ parameters) is loaded from the ImageNet-pretrained checkpoint, which is identical across all runs.
The original $2048{\to}1000$ head is discarded; the replacement head (\texttt{fc}, $2{,}049$
parameters) is the only randomly initialised component.
All parameters have \texttt{requires\_grad=True}; no layer is frozen during training.
}
\small
\setlength{\tabcolsep}{4pt}
\begin{tabular}{llrll}
\toprule
Component & Layer & Params & Init source & Trainable \\
\midrule
\multirow{2}{*}{Stem}
  & \texttt{conv1} \ $7{\times}7$, $3{\to}64$, stride 2
  & 9{,}408 & ImageNet pretrained & Yes \\
  & \texttt{bn1} \ scale + bias
  & 128 & ImageNet pretrained & Yes \\
\midrule
\multirow{2}{*}{layer1 (3 blocks)}
  & Block 0: conv+BN${\times}3$ + downsample conv+BN
  & 75{,}008 & ImageNet pretrained & Yes \\
  & Blocks 1--2: conv+BN${\times}3$ each
  & 140{,}800 & ImageNet pretrained & Yes \\
\midrule
\multirow{2}{*}{layer2 (4 blocks)}
  & Block 0: conv+BN${\times}3$ + downsample conv+BN
  & 379{,}392 & ImageNet pretrained & Yes \\
  & Blocks 1--3: conv+BN${\times}3$ each
  & 840{,}192 & ImageNet pretrained & Yes \\
\midrule
\multirow{2}{*}{layer3 (6 blocks)}
  & Block 0: conv+BN${\times}3$ + downsample conv+BN
  & 1{,}512{,}448 & ImageNet pretrained & Yes \\
  & Blocks 1--5: conv+BN${\times}3$ each
  & 5{,}585{,}920 & ImageNet pretrained & Yes \\
\midrule
\multirow{2}{*}{layer4 (3 blocks)}
  & Block 0: conv+BN${\times}3$ + downsample conv+BN
  & 6{,}039{,}552 & ImageNet pretrained & Yes \\
  & Blocks 1--2: conv+BN${\times}3$ each
  & 8{,}925{,}184 & ImageNet pretrained & Yes \\
\midrule
avgpool & Global average pool $2048{\times}1{\times}1 \to 2048$ & 0 & --- & --- \\
\midrule
\textbf{fc head} (replaced)
  & \texttt{fc.weight} $2048{\to}1$
  & \textbf{2{,}048} &  random & Yes \\
  & \texttt{fc.bias} $1$
  & \textbf{1} &  random & Yes \\
\midrule
\textbf{Total} & & \textbf{23{,}510{,}081} & & \textbf{all} \\
\bottomrule
\end{tabular}
\label{tab:resnet50_params}
\end{table*}

The original $2048{\to}1000$ head is replaced by a new $2048{\to}1$ linear layer with \texttt{fc.weight} $\sim \mathcal{N}(0,\,0.02^2)$ and \texttt{fc.bias} from Kaiming-Uniform. All $23{,}510{,}081$ parameters are trained end-to-end from the first batch.

\section{Additional numerical results}

In the main paper experiment, one source of run-to-run variability are uncontrolled: the $2{,}049$ fc head values are drawn from an unseeded RNG at process start, and we present results of single run. In Table~\ref{tab:link_crossdataset} results, \texttt{random.seed} are all set to the seed value before model construction, fixing the fc head initialisation. This table lists accuracy of the FastDIRE on the five cross-dataset test sets. The average is taken over four different seed choices. We can see that FastDIRE maintains a stable performance. 

\begin{table}[h]
\centering
\small
\caption{%
Per-seed cross-domain accuracy for FastDIRE $N=3$. All listed test sets are unseen during training. CelebA-HQ fakes come from SDv2, DALL-E2, DFIF, and Midjourney; ImageNet fakes are from ADM.}
\setlength{\tabcolsep}{5pt}
\begin{tabular}{lccccc}
\toprule
Seed & ImageNet & \multicolumn{4}{c}{CelebA-HQ} \\
\cmidrule(lr){2-2} \cmidrule(lr){3-6}
& ADM & SDv2 & DALL-E2 & DFIF & Midjourney \\
\midrule
1   & 100.0 & 100.0 & 100.0 & 100.0 & 100.0 \\
2   & 100.0 & 100.0 & 100.0 & 100.0 & 100.0 \\
3   & 100.0 & 100.0 & 100.0 & 100.0 & 100.0 \\
4   & 100.0 & 100.0 & 100.0 & 100.0 & 100.0 \\
Avg. & 100.0 & 100.0 & 100.0 & 100.0 & 100.0 \\
\bottomrule
\end{tabular}
\label{tab:link_crossdataset}
\end{table}

\end{document}